\documentclass[11pt]{article}

\usepackage[margin=1in]{geometry}
\usepackage[T1]{fontenc}
\usepackage{lmodern}
\usepackage{microtype}
\usepackage{amsmath,amssymb,amsthm}
\usepackage{booktabs}
\usepackage{graphicx}
\usepackage{adjustbox} %
\usepackage{placeins} %
\usepackage{array} %
\usepackage{float} %
\usepackage[round]{natbib}
\usepackage{xcolor}
\usepackage[colorlinks=true,linkcolor=blue!50!black,citecolor=blue!50!black,urlcolor=blue!50!black]{hyperref}
\input{generated/numbers}

\newtheorem{proposition}{Proposition}

\title{When the target is still in the input: how added corruptions change what masked pretraining learns in medical imaging}
\author{Tirthajit Baruah \qquad Punit Rathore\\[3pt]
  Indian Institute of Science, Bengaluru, India}
\date{}

\newcommand{\Mix}{Mix}

\begin{document}

\maketitle

\begin{abstract}
Self-supervised pretraining for medical images often restores patches damaged by several corruptions at once, such as masking, noise and rotation, on the assumption that each corruption teaches something useful. In our initial experiments, which varied corruption strengths, how corruptions are combined and auxiliary objectives, no combination reliably improved on its best component. To understand why, we study the simplest composite case in a controlled setup rather than propose a method. A small vision transformer learns to restore corrupted patches of CT and MRI images; we add noise, rotation or an unchanged copy of the patch to masking under one loss and compare what the encoder learns with masking alone, using a control that separates seeing masking less often from the added corruption's own objective. In our experiments, on tasks defined by anatomy (organ classification in CT and prostate segmentation in MRI), adding a corruption never improved the frozen features and often weakened them, mainly through its own objective; the copy, whose target is its own input, hurt most. On segmentation of COVID-19 lesions in chest CT, adding noise improved them. These differences were largest for frozen encoders with few labels and mostly vanished with fine-tuning. A simple formal analysis offers an explanation consistent with these results: masking's loss is computed only at hidden patches, so it leaves free how the encoder describes the patches it can see, and an added corruption whose target stays in the input fills that freedom at little cost to masking and without opposing its gradient. In these experiments, whether this helped or hurt depended on whether the task needed anatomy or local appearance. We condense the results into four practices for designing single and composite patch corruptions. \noindent\textbf{Code:} \url{https://github.com/tirthajit/target-in-input}
\end{abstract}


\section{Introduction}

Self-supervised pretraining that restores corrupted images is widely used in medical image analysis, where labels are scarce. Models Genesis restores CT and MRI volumes from intensity changes, pixel shuffling and in- and out-painting \citep{zhou2021models}, and masked image modelling restores hidden patches \citep{he2022masked,xie2022simmim} and transfers well to 3D medical images \citep{chen2023masked,tang2022self}. Recent methods combine masking with other corruptions, such as noise and downsampling \citep{valanarasu2024disruptive}, or restore rotated patches while predicting how they were perturbed \citep{baruah2026tfpp}. The assumption behind such combinations is intuitive: each corruption poses a different restoration problem, so each should teach the encoder something the others do not.

This assumption is rarely tested on its own, because combinations are proposed and evaluated as whole methods, usually after long pretraining and full fine-tuning. There is also a reason to doubt it. A restoration problem teaches only what it forces the encoder to infer. Masking removes a patch, so its content must be predicted from the surrounding anatomy. Other corruptions leave part of their target in the input: a noisy patch keeps a degraded version of its content and a rotated patch keeps every pixel, so the encoder can restore them largely by carrying the patch's own content forward instead of reading the context. Adding such corruptions to masking could then weaken what masking teaches rather than add to it. For anyone designing pretraining for CT or MRI, this decides whether a richer set of corruptions is worth using.

Our own initial experiments did not bear the assumption out. On natural images and abdominal CT, we varied the strength of each corruption, how two corruptions are combined (on the same patches, on different patches or images, in separate views, or one after the other), the share of each, and auxiliary objectives that predict the applied corruption, and we tried standard multi-task remedies such as loss re-weighting, separate decoders and gradient surgery between the two corruptions' losses. No combination of two corruptions was significantly better than the better of the two alone, several were clearly worse, and the auxiliary objectives gave no consistent gain (Appendix~\ref{app:initial}).

To understand why, we study how an added corruption changes what masked pretraining learns, rather than propose a method or aim for higher scores. We ask four questions:
\begin{enumerate}
  \item[\textbf{RQ1.}] Does adding a second corruption to masking improve the learned features?
  \item[\textbf{RQ2.}] Does any change come from seeing masking less often, or from the added corruption's own objective?
  \item[\textbf{RQ3.}] What property of the added corruption predicts the harm?
  \item[\textbf{RQ4.}] When do these changes matter for downstream tasks?
\end{enumerate}

To answer them, we take the simplest composite case and control everything else: a small vision transformer restores patch-corrupted images under a single loss, and only the corruptions change between experiments. We compare masking alone with \Mix{}es in which half of the images are masked and the other half get a partner corruption: noise, rotation, or a \emph{copy} that selects patches but leaves them unchanged, so that its target is its own input. A \Mix{} whose partner images carry no loss separates the cost of seeing masking less often (\emph{dilution}) from the effect of the partner's own objective (\emph{interference}). We pretrain on abdominal CT for classification and on prostate MRI and chest CT for segmentation, and read the encoders both frozen and fine-tuned. The organ and prostate labels follow anatomy, whereas the chest CT masks mark lesions, so the tasks also differ in what they need from the encoder. The encoder is small and the classification images are 64 pixels, so that every experiment can be repeated over three seeds together with its controls. Absolute scores are therefore modest, and every conclusion rests on paired comparisons.

Our contributions are:
\begin{itemize}
  \item a controlled setup that isolates what an added corruption contributes to masked pretraining, with a dilution control that separates seeing masking less often from the added corruption's own objective (Sect.~\ref{sec:setup});
  \item evidence on CT and MRI that the answer depends on the task, condensed into four practices for designing single and composite patch corruptions (Sects.~\ref{sec:main} and~\ref{sec:takeaways});
  \item a simple formal account of the main observation: what each corruption leaves missing about its target, in bits, and how an added corruption chooses among the encoders that solve masking equally well (Sects.~\ref{sec:setup} and~\ref{sec:why}).
\end{itemize}

\begin{figure}[t]
  \centering
  \includegraphics[width=\linewidth]{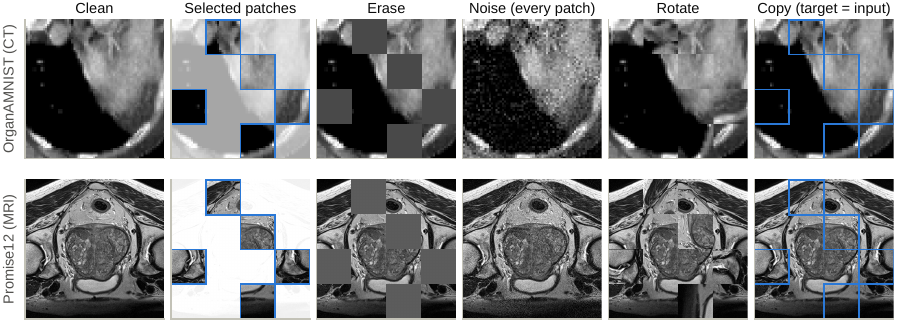}
  \caption{The corruptions, on a $4\times4$ grid of patches. Erase, rotation and copy act on a random 30\% of the patches (outlined); noise acts on every patch. Erase leaves nothing of the patch, noise leaves a degraded version, rotation leaves every pixel in a new arrangement, and the copy leaves the patch unchanged, so its target is its own input.}
  \label{fig:corruptions}
\end{figure}

\section{Related work}

\paragraph{Corruption-based pretraining.} Denoising autoencoders \citep{vincent2008extracting} and context encoders \citep{pathak2016context} learn by undoing a corruption, and masked autoencoders scale this to vision transformers \citep{he2022masked,xie2022simmim}. Medical methods often combine corruptions or tasks. Models Genesis composes four transformations \citep{zhou2021models}, Disruptive Autoencoders add noise and downsampling to local masking \citep{valanarasu2024disruptive}, Swin UNETR pretraining pairs masked inpainting with rotation prediction and contrastive coding \citep{tang2022self}, and rotation of images, sub-volumes or patches is a pretext of its own \citep{gidaris2018unsupervised,zhuang2019self,baruah2026tfpp}. These works evaluate each combination as a whole. We isolate what an added corruption contributes to masking, with a control for how often masking is seen. On natural images, combining self-supervised tasks in separate heads improved transfer \citep{doersch2017multi}; our corruptions share one loss and one decoder, so they interact directly.

\paragraph{What objectives teach, and why combinations fail.} Theory ties what masked autoencoders learn to the latent variables that the visible context shares with the hidden patch \citep{kong2023understanding}, and the objective shapes the features, with masked modelling emphasising high-frequency texture \citep{park2023self}. MAE and SimMIM compute the loss only on the masked patches, after finding that also predicting the visible pixels lowers accuracy \citep{he2022masked,xie2022simmim}; why it does was left open. Negative transfer in multi-task learning is often blamed on conflicting gradients \citep{yu2020gradient}, and features that collapse into a few directions are measured by their effective rank \citep{roy2007effective,garrido2023rankme,jing2022understanding}. Our formal account uses only textbook tools, the chain rule of information \citep{cover2006elements} and the behaviour of weighted objectives, applied to mixtures of corruptions.

\section{Study design}
\label{sec:setup}

\paragraph{Patch-restoration pretraining.} An image $x\in[0,1]^{C\times H\times W}$ is divided into a $4\times4$ grid of patches. A corruption $c$ selects each patch independently with probability $p_c$ and transforms the selected patches, giving the corrupted image $\tilde x$ and the set $M$ of corrupted pixels. A ViT-Tiny encoder \citep{dosovitskiy2021image,touvron2021training} and a per-token two-layer MLP decoder $f$ restore the image. They are trained with the Charbonnier error \citep{charbonnier1994two} on the corrupted pixels,
\begin{equation}
  \mathcal{L} = \frac{1}{|M|}\sum_{u\in M}\sqrt{\big(f(\tilde x)_u - x_u\big)^2+\epsilon^2},\qquad \epsilon=10^{-3},
  \label{eq:loss}
\end{equation}
where $M$ pools the corrupted pixels of all images in a batch. This is the reconstruction objective of TFPP \citep{baruah2026tfpp} in 2D, without its prediction heads.

\paragraph{Corruptions (Figure~\ref{fig:corruptions}).} \emph{Erase}, our masking corruption, fills a selected patch with the dataset mean ($p=0.3$). \emph{Noise} adds Gaussian noise with $\sigma=0.05$ or $0.1$, drawn per patch, and clips to $[0,1]$; it damages every patch ($p=1$). \emph{Rotation} applies one of the seven non-identity symmetries of the square ($p=0.3$), so every pixel remains and only its position changes. \emph{Copy} selects patches ($p=0.3$) and leaves them unchanged, so its loss is plain autoencoding of those patches. The settings of erase, noise and rotation are each the best one in a strength sweep on natural images; for noise, the sweep varied $\sigma$, and noise always covered every patch. The copy uses erase's rate.

\paragraph{What each corruption leaves missing.} For a corrupted patch, write $T$ for its clean pixels and $V$ for what the encoder sees in their place. The \emph{missing information} $H(T\mid V)$ is how much the corrupted patch no longer tells about its target, in bits \citep{cover2006elements}; the encoder can supply it only from the rest of the image, and only as far as the image allows. Erase leaves all of it missing, $H(T\mid V)=H(T)$, and the copy none. Rotation leaves at most $\log_2 7\approx2.8$ bits missing, however detailed the patch: knowing which of the seven symmetries was applied recovers $T$ from $V$ exactly. Noise leaves out the detail it destroyed, which has no such bound (Appendix~\ref{app:proofs}). Section~\ref{sec:rq3} uses this quantity to order the corruptions.

\paragraph{\Mix{}es and the dilution control.} In a \Mix, each image is corrupted by erase with probability $\pi=0.5$ and by the partner otherwise; each corruption keeps its own share of patches, and one loss (Eq.~\ref{eq:loss}) covers all corrupted pixels. A \Mix{} therefore halves how often the encoder sees masking and adds the partner's objective. To separate the two, the \emph{dilution control} pairs erase with a copy at rate 0, so that the partner images carry no loss. Because Eq.~\ref{eq:loss} averages over the corrupted pixels of a batch, the dilution control has the same expected loss and gradient as erase alone, estimated from half as many masked images: it changes how many masked images are seen per step, not the objective (Appendix~\ref{app:proofs}). With the copy at rate 0.3, the partner leaves nothing missing, the extreme case. For any readout $A$, the change caused by adding partner $c$ then splits into two parts:
\begin{equation}
  \underbrace{A(\Mix_c)-A(\text{erase})}_{\text{total change}} \;=\; \underbrace{A(\Mix_\varnothing)-A(\text{erase})}_{\text{dilution}} \;+\; \underbrace{A(\Mix_c)-A(\Mix_\varnothing)}_{\text{interference of } c}.
  \label{eq:decomp}
\end{equation}

\paragraph{Datasets.} We use one CT classification dataset and two segmentation datasets, one MRI and one CT. \emph{OrganAMNIST} \citep{yang2023medmnist,doerrich2025rethinking} contains 64-pixel axial abdominal CT slices of 11 organs \citep{bilic2023liver}, with 34,581 training and 17,778 test images; each classification run sees about 10 million images (289 epochs). From MedSegBench \citep{kus2024medsegbench}, at $512\times512$ pixels, \emph{Promise12} is prostate MRI with 1,473 slices \citep{litjens2014evaluation}, and \emph{MosMedPlus} is chest CT with 2,729 slices whose masks mark COVID-19 lesions, such as ground-glass opacities and consolidations; MedSegBench builds it from MosMedData \citep{morozov2020mosmeddata}, the MedSeg COVID datasets \citep{medseg2021covid} and a Kaggle collection.\footnote{\urlstyle{same}\url{https://www.kaggle.com/datasets/maedemaftouni/covid19-ct-scan-lesion-segmentation-dataset}} Organ classes and prostate boundaries are defined by anatomy; lesions are local changes that the surrounding anatomy does not determine. Encoders are pretrained on each dataset's training images. We repeated the experiments on retinal OCT and fetal ultrasound; Appendix~\ref{app:other} reports them.

\paragraph{Readouts and statistics.} For classification we report $k$-NN accuracy on the final features and, with 1\%, 10\% or 100\% of the labels, a linear probe on the same features and fine-tuning (\emph{FT}); the 1\% and 10\% subsets are class-balanced. For segmentation we report test Dice of a linear head on the frozen encoder (\emph{Linear}) and of a light decoder fine-tuned with the encoder on 10\% of the training images. Every arm is run with seeds 1--3, and we report the mean and its 95\% $t$-interval. We compare each \Mix{} with erase alone by the paired difference over seeds, and call it significant when its 95\% interval excludes zero. We do not correct for multiple comparisons; instead, we give most weight to patterns that repeat across datasets, readouts or arms. We also record the masking term's training loss, the gradients of the two corruptions and the effective rank of the features \citep{garrido2023rankme}; Appendix~\ref{app:evidence} reports them. Appendix~\ref{app:details} lists all settings.

\section{Results}
\label{sec:main}

\begin{table}[t]
  \centering
  \caption{Main results on CT and MRI: one frozen readout and fine-tuning on 10\% of the labels or images, per dataset (mean $\pm$ 95\% interval over three seeds). Classification: accuracy (\%); segmentation: test Dice (\%). OrganAMNIST and Promise12 labels follow anatomy; MosMedPlus masks mark lesions. Erase + nothing is the dilution control. $\uparrow$/$\downarrow$: a \Mix{} differs significantly from erase alone (paired). Bold: best pretraining per column.}
  \label{tab:main}
  \small\setlength{\tabcolsep}{3pt}
  \begin{adjustbox}{max width=\linewidth}\begin{tabular}{lcccccc}
\toprule
& \multicolumn{2}{c}{OrganAMNIST (CT, accuracy)} & \multicolumn{2}{c}{Promise12 (MRI, Dice)} & \multicolumn{2}{c}{MosMedPlus (CT, Dice)} \\
\cmidrule(lr){2-3}\cmidrule(lr){4-5}\cmidrule(lr){6-7}
Pretraining & $k$-NN & FT 10\% & Linear & FT 10\% & Linear & FT 10\% \\
\midrule
Random init & 59.5{\scriptsize\,$\pm$\,1.3} & 90.1{\scriptsize\,$\pm$\,1.0} & 65.3{\scriptsize\,$\pm$\,0.9} & 83.8{\scriptsize\,$\pm$\,1.7} & 26.7{\scriptsize\,$\pm$\,0.6} & 77.3{\scriptsize\,$\pm$\,0.4} \\
Erase (masking) & \textbf{89.6}{\scriptsize\,$\pm$\,1.1} & 94.6{\scriptsize\,$\pm$\,0.2} & \textbf{74.6}{\scriptsize\,$\pm$\,1.0} & 85.5{\scriptsize\,$\pm$\,1.3} & 58.4{\scriptsize\,$\pm$\,1.6} & 78.4{\scriptsize\,$\pm$\,0.6} \\
Noise & 77.0{\scriptsize\,$\pm$\,1.6} & 93.7{\scriptsize\,$\pm$\,0.1} & 72.1{\scriptsize\,$\pm$\,2.4} & 85.2{\scriptsize\,$\pm$\,0.9} & \textbf{63.9}{\scriptsize\,$\pm$\,2.6} & 78.6{\scriptsize\,$\pm$\,0.4} \\
Rotate & 73.5{\scriptsize\,$\pm$\,5.5} & 92.1{\scriptsize\,$\pm$\,0.8} & 73.3{\scriptsize\,$\pm$\,1.0} & \textbf{85.8}{\scriptsize\,$\pm$\,0.5} & 63.6{\scriptsize\,$\pm$\,0.2} & 78.0{\scriptsize\,$\pm$\,1.8} \\
\midrule
Erase + noise & 83.2{\scriptsize\,$\pm$\,3.1}\textsuperscript{$\downarrow$} & \textbf{94.9}{\scriptsize\,$\pm$\,0.3} & 72.6{\scriptsize\,$\pm$\,0.8}\textsuperscript{$\downarrow$} & 85.4{\scriptsize\,$\pm$\,0.7} & 63.4{\scriptsize\,$\pm$\,2.6}\textsuperscript{$\uparrow$} & \textbf{78.7}{\scriptsize\,$\pm$\,1.1} \\
Erase + rotate & 77.5{\scriptsize\,$\pm$\,0.8}\textsuperscript{$\downarrow$} & 94.9{\scriptsize\,$\pm$\,0.9} & 73.3{\scriptsize\,$\pm$\,1.8} & 84.9{\scriptsize\,$\pm$\,0.8} & 57.4{\scriptsize\,$\pm$\,5.6} & 77.8{\scriptsize\,$\pm$\,1.2} \\
Erase + copy & 63.1{\scriptsize\,$\pm$\,4.1}\textsuperscript{$\downarrow$} & 93.3{\scriptsize\,$\pm$\,0.6}\textsuperscript{$\downarrow$} & 69.9{\scriptsize\,$\pm$\,2.8}\textsuperscript{$\downarrow$} & 84.1{\scriptsize\,$\pm$\,2.0}\textsuperscript{$\downarrow$} & 58.3{\scriptsize\,$\pm$\,4.4} & 78.5{\scriptsize\,$\pm$\,1.1} \\
Erase + nothing & 89.4{\scriptsize\,$\pm$\,1.2}\textsuperscript{$\downarrow$} & 94.7{\scriptsize\,$\pm$\,0.6} & 72.8{\scriptsize\,$\pm$\,1.2}\textsuperscript{$\downarrow$} & 84.9{\scriptsize\,$\pm$\,1.2} & 56.4{\scriptsize\,$\pm$\,2.0} & 78.3{\scriptsize\,$\pm$\,0.6} \\
\bottomrule
\end{tabular}
\end{adjustbox}
\end{table}

\subsection{RQ1: Does adding a corruption help?}
\label{sec:rq1}

Table~\ref{tab:main} summarises the main results. On the two anatomy tasks, erase was the strongest single corruption for frozen features: it raised CT $k$-NN accuracy by \res{org-gain-knn-a} points over a random encoder and MRI Dice by \res{pro-gain-lin-a}, and adding a partner never made the frozen features significantly better. The copy hurt on both. On CT, noise and rotation also lowered $k$-NN accuracy, and on MRI, noise lowered Dice while rotation did not. The lesion task behaved differently. On MosMedPlus, noise and rotation alone gave better frozen features than erase alone, and adding noise to erase raised frozen Dice by \res{mos-d-lin-mixN-a} points, while rotation and the copy made no significant difference. Over all \res{main-frozen-total} frozen comparisons (three partners on each dataset), \res{main-frozen-below} were significantly worse than erase alone, all on the anatomy tasks, and \res{main-frozen-above} was better, noise on MosMedPlus. The replication sets agree (Appendix~\ref{app:other}): on fetal ultrasound, whose labels are anatomical, no partner helped, and on retinal OCT, rotation and the copy lowered $k$-NN accuracy while noise did not.

\subsection{RQ2: Dilution or interference?}
\label{sec:rq2}

\begin{figure}[t]
  \centering
  \includegraphics[width=\linewidth]{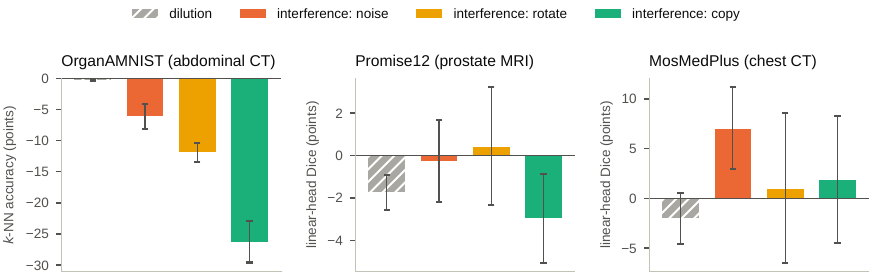}
  \caption{Each \Mix{}'s change in the frozen features against erase alone, split into dilution (hatched; the dilution control) and the interference of each partner (Eq.~\ref{eq:decomp}). Each panel is one dataset on its own scale: $k$-NN accuracy points for CT classification, linear-head Dice points for segmentation. Bars: mean over seeds; whiskers: 95\% interval. Numbers, and the same split after fine-tuning: Table~\ref{tab:decompall}.}
  \label{fig:decomp}
\end{figure}

Figure~\ref{fig:decomp} splits each \Mix{}'s change into dilution and interference (Eq.~\ref{eq:decomp}). On CT, seeing masking on only half of the images cost almost nothing (\res{org-dil-fr} $k$-NN points), so the loss came from the partners' own objectives, and it grew from noise to rotation to the copy. On MRI, dilution itself cost \res{pro-dil-fr-a} Dice, which accounts for noise's small loss; the copy interfered beyond it, and rotation did not interfere. On MosMedPlus, dilution cost about as much as on MRI, though not significantly, and the gain from noise came from its own objective: the noise \Mix{} exceeded the dilution control by \res{mos-intN-fr-a} Dice. A partner's own objective can therefore help as well as hurt, depending on the task. The two objectives did not pull against each other: within the single loss, the encoder gradients of the erase term and of the partner term were never opposed on average, on any dataset (Appendix~\ref{app:evidence}). Section~\ref{sec:why} shows how interference can arise without such conflict.

\subsection{RQ3: What predicts the harm?}
\label{sec:rq3}

In CT classification, where the harm was largest, it followed the missing information of Sect.~\ref{sec:setup}: the less a partner leaves missing, the more it interfered, from noise to rotation to the copy (Figure~\ref{fig:decomp}, left). Noise interfered least, although it covers every patch and so held the largest share of the corrupted pixels. OCT shows the same order (Appendix~\ref{app:evidence}). Rotation illustrates how little a corruption can leave missing while changing almost every pixel. A wrongly oriented patch differs from its target nearly everywhere, yet correcting it takes at most 2.8 bits, and these bits are local: a small network that sees only the rotated CT patch names the applied symmetry \res{org-rotid}\% of the time (chance: 14\%), but \res{org-rotid2}\% with a 2-pixel border of its neighbours (Appendix~\ref{app:details}). The order does not set the sizes, though: rotation leaves barely more missing than the copy, yet hurt about half as much. Nor does the order carry over to segmentation: on MRI and fetal ultrasound, the copy's own objective lowered Dice while rotation's did not, and on MosMedPlus noise helped. Section~\ref{sec:discussion} returns to both points.

\subsection{RQ4: When do the differences matter?}
\label{sec:rq4}

\begin{figure}[t]
  \centering
  \includegraphics[width=0.6\linewidth]{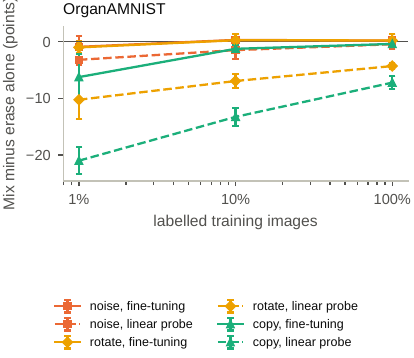}
  \caption{CT (OrganAMNIST): change of each \Mix{} against erase alone as labels grow, for a linear probe on the final features (dashed) and fine-tuning (solid). Whiskers: 95\% interval of the paired difference.}
  \label{fig:labels}
\end{figure}

The differences lie more in the frozen features than in what the encoder can become. On CT, the copy cost a linear probe \res{org-d-lin1-mixC-a} points with 1\% of the labels but \res{org-d-lin100-mixC-a} with all of them (Figure~\ref{fig:labels}), and fine-tuning closed most of the gap: with 10\% of the labels, only the copy still cost accuracy. On MRI and MosMedPlus, fine-tuning on 10\% of the images brought every \Mix{} within \res{pro-ft10-maxgap} and \res{mos-ft10-maxgap} Dice of erase alone, including the noise \Mix{} that had helped the frozen MosMedPlus encoder, and interference largely vanished on all three datasets (Appendix~\ref{app:evidence}). Pretraining itself shows the same pattern, as reported for natural images \citep{newell2020useful}: over a random encoder, erase raised frozen Dice by \res{pro-gain-lin-a} points on MRI and \res{mos-gain-lin-a} on MosMedPlus, but fine-tuned Dice by only \res{pro-gain-ft10-a} and \res{mos-gain-ft10-a}.

\section{Discussion}
\label{sec:discussion}

\subsection{Why an added corruption can change the features at little cost to masking}
\label{sec:why}

Two observations need explaining: the partners changed the frozen features a great deal, yet their gradients never opposed masking's. A simple property of weighted objectives accounts for both. Write $L_M$ and $L_P$ for the expected masking and partner losses. Eq.~\ref{eq:loss} weights the two by their shares of the corrupted pixels, so in expectation a \Mix{} minimises $L_w=(1-w)\,L_M+w\,L_P$, where $w$ is the partner's share. Let $\mathcal{S}$ be the set of encoder and decoder weights that minimise $L_M$, the solutions of masking, and assume, as is standard, that both losses are continuous, $L_P$ is bounded below, and the sublevel sets of $L_M$ are bounded.

\begin{proposition}\label{prop:select}
Let $\theta_w$ minimise $L_w$ for some $w\in(0,1)$. Then:
\begin{enumerate}
  \item[(a)] $L_P(\theta_w)\le\min_{\theta\in\mathcal{S}}L_P(\theta)$: the \Mix{} serves the partner at least as well as the best solution of masking does;
  \item[(b)] $L_M(\theta_w)-\min L_M\le\frac{w}{1-w}\big(\min_{\theta\in\mathcal{S}}L_P(\theta)-L_P(\theta_w)\big)$: masking pays a price that shrinks with $w$;
  \item[(c)] as $w\to0$, every limit point of $\theta_w$ minimises $L_P$ over $\mathcal{S}$: the \Mix{} approaches the solution of masking that the partner prefers.
\end{enumerate}
\end{proposition}

The proof compares $\theta_w$ with any solution of masking (Appendix~\ref{app:proofs}). Point (c) is the important one: as the partner's share falls, the \Mix{} need not drift back towards the encoder that erase alone finds, so even a small dose can change the features. No conflict is needed for this: on $\mathcal{S}$, masking's gradient is zero, so moving between its solutions costs it nothing. This is the familiar way in which a small regulariser chooses among equally good solutions; what matters here is where masking leaves such a choice.

Masking leaves this choice where frozen readouts look. Its loss is computed only at hidden patches, so it never directly sets how the final features describe a patch the encoder can see, yet these are the features a frozen readout uses on clean images. A partner whose target stays in the input trains exactly these features to describe their own patch, and does so more purely the less it leaves missing. Whether that suits a task is a separate question, taken up in Sect.~\ref{sec:help}.

Our measurements are consistent with this reading, though they do not prove it. On both classification sets, adding a partner changed the masking loss by a few percent at most, while frozen accuracy fell by up to 26 points: on OrganAMNIST, the copy raised the masking loss by \res{org-mloss-C-a}\% and cost \res{org-intC-fr-a} $k$-NN points, whereas dilution raised it more (\res{org-mloss-dil-a}\%) and cost almost nothing (Appendix~\ref{app:evidence}). How well masking was solved thus did not track the features. On both classification sets, every partner also changed the geometry of the features, even where it did not hurt: on OCT, noise lowered their effective rank from \res{oct-erank-erase-m} to \res{oct-erank-mixN-m} without significantly lowering $k$-NN accuracy (Appendix~\ref{app:evidence}). In addition, the gradients of the two terms were never opposed on average, and fine-tuning, which trains the features of visible patches directly, removed most differences (Sect.~\ref{sec:rq4}). The same reading may explain why MAE and SimMIM lose accuracy when the visible pixels are also predicted: that adds a copy-like term to masking. Proposition~\ref{prop:select} concerns the best weights rather than the path of training, so it predicts directions rather than sizes. On the shorter segmentation runs, the noise and copy partners did raise the masking loss more, so there they also competed with masking.

\subsection{When does an added corruption help?}
\label{sec:help}

In our results, features that describe the visible patch served organ classes and organ boundaries poorly, as these follow anatomy, but they can suit lesions, which the surrounding anatomy predicts less well. MosMedPlus, which we added after the other experiments, fits this: there, noise and rotation alone beat masking alone, and adding noise to masking improved the frozen features through noise's own objective. On retinal OCT, whose classes differ by lesions on a shared anatomy, adding noise did not lower $k$-NN accuracy, unlike rotation and the copy (Appendix~\ref{app:other}). Whether lesion tasks in general favour such partners remains to be tested on more lesion datasets.

\subsection{Takeaways for designing patch corruptions}
\label{sec:takeaways}

Based on these experiments, we suggest four practices for designing single and composite patch corruptions for medical pretraining.
\begin{enumerate}
  \item[(i)] \emph{Ask what a corruption leaves missing.} A corruption that leaves its target in the input, such as the copy, rotation and, in part, noise, can be undone largely from the patch itself, so it mainly trains the encoder to describe the patch it sees; masking, which leaves nothing, trains it to infer from context. In our classification experiments, the less an added corruption left missing, the more it interfered.
  \item[(ii)] \emph{Match the corruption to the task.} Masking alone suited the tasks defined by anatomy, whereas noise or rotation alone, and noise added to masking, suited the lesion task.
  \item[(iii)] \emph{Judge an addition by the features, against a dilution control.} An added corruption need not raise the masking loss or oppose its gradient, so neither reliably signals harm. Compare each addition with masking alone and with a dilution control, using frozen features and few labels.
  \item[(iv)] \emph{Expect fine-tuning to hide the differences.} After fine-tuning, even on 10\% of the labels or images, they mostly vanished, as did much of the benefit of pretraining itself. The choice of corruptions mattered most for frozen encoders and few labels.
\end{enumerate}

\subsection{Scope and outlook}

We studied the simplest composite case, one corruption added to masking under one loss and one decoder, in 2D with a small encoder, so that every comparison could be run with its controls over three seeds. In our initial experiments, no other way of combining two corruptions did better than the better of the two alone (Appendix~\ref{app:initial}), and across the five datasets of this study, an added corruption never improved the frozen features where the labels follow anatomy. These results need not contradict reports that combined corruptions help: such methods are usually evaluated after long pretraining and full fine-tuning, where, in our experiments, the differences between corruptions largely vanished, so other choices in the protocol can decide small gains. Natural next steps are 3D volumes and larger encoders, more lesion datasets, composite objectives with auxiliary prediction heads, corruptions that differ only in how much of the image they cover, and segmentation, where missing information did not order the harm.

\section{Conclusion}

Motivated by initial experiments in which combining corruptions never reliably helped, we set out to understand what an added corruption teaches masked pretraining for CT and MRI, in a controlled setup rather than to raise a score. In our experiments, on tasks defined by anatomy, a second corruption never helped the frozen features and often hurt them, mainly through its own objective rather than through dilution or opposing gradients. On a lesion task, adding noise helped. A simple formal account fits these results: masking leaves free how the encoder describes the patches it can see, and an added corruption whose target stays in the input fills that freedom at little cost to masking. In our experiments, this helped only where the task depended on local appearance. We condense these results into four practices (Sect.~\ref{sec:takeaways}). Above all, when composing corruptions for medical pretraining, an addition should be kept only if a dilution-controlled comparison shows that it helps the task at hand.

\section*{Acknowledgements}
We used Claude, a large language model, to help write the code, refine the formal analysis, and polish the draft text. The authors reviewed all content and take full responsibility for it.

\FloatBarrier
\bibliographystyle{plainnat}
\bibliography{refs}

\appendix

\section{Implementation details}
\label{app:details}

\begin{table}[H]
  \centering
  \caption{Pretraining and evaluation settings.}
  \label{tab:hyper}
  \small
  \begin{tabular}{p{0.19\linewidth}p{0.4\linewidth}p{0.31\linewidth}}
    \toprule
    & Classification & Segmentation \\
    \midrule
    Images & 64 px & 512 px \\
    Tokens & $8\times8$ of 8 px & $32\times32$ of 16 px \\
    Corruption grid & $4\times4$ patches & $4\times4$ patches \\
    Encoder & ViT-Tiny: 12 blocks, width 192, 3 heads & same \\
    Decoder & per-token two-layer MLP & same \\
    Optimiser & AdamW, $\beta=(0.9, 0.95)$, weight decay 0.05, cosine schedule, 5\% warm-up & same \\
    Learning rate, batch & $10^{-3}$, 512 & $3\times10^{-4}$, 64 \\
    Images seen & $\approx$10M: 289 / 103 epochs (OrganAMNIST / OCTMNIST) & 400k \\
    Augmentation & random crop; horizontal flip except on CT & none \\
    Seeds & 1, 2, 3 & 1, 2, 3 \\
    \midrule
    Frozen readouts & $k$-NN: $k=20$, temperature 0.07, cosine similarity; linear probe: SGD, 100 epochs, learning rate picked on a 10\% validation split & linear head: 2,000 steps, batch 16 \\
    Fine-tuning & AdamW, learning rate $5\times10^{-4}$, layer decay 0.75; 200 / 100 / 50 epochs with 1 / 10 / 100\% of the labels & UNETR-style decoder: 2,000 steps, batch 16 \\
    \bottomrule
  \end{tabular}
\end{table}

The dilution control runs the copy at $p=0$. MedSegBench stores the MosMedPlus slices in three channels; as CT is grayscale, we use one channel (Rec.~601 luma). The local restorers of Sect.~\ref{sec:rq3} are small MLPs trained, without any pretraining, to restore one corrupted patch and to name the applied symmetry, from the patch alone or with a 2-pixel border of its neighbours. As a check on erase, we also pretrained with token masking at a 75\% ratio, a standard masked-modelling setting; its frozen Dice did not differ significantly from that of erase alone on Promise12 (\res{pro-d-lin-mim}) or MosMedPlus (\res{mos-d-lin-mim}). The \res{n-trained} pretraining runs of this project, including the sweeps behind the corruption settings, took \res{train-gpuh} GPU-hours in total.

\FloatBarrier
\section{Proofs}
\label{app:proofs}

\paragraph{Missing information (Sect.~\ref{sec:setup}).} Pixel values are 8-bit, so $T$ is discrete and $H(T\mid V)$ is an ordinary conditional entropy \citep{cover2006elements}. For the copy, $V=T$, so $H(T\mid V)=0$. For erase, $V$ is a constant, so $H(T\mid V)=H(T)$. For rotation, $V=g(T)$, with $g$ drawn from the seven non-identity symmetries of the square independently of $T$. Since $T=g^{-1}(V)$,
\[
  H(T\mid V)\;\le\;H(T,g\mid V)\;=\;H(g\mid V)+H(T\mid V,g)\;=\;H(g\mid V)\;\le\;\log_2 7 .
\]
For noise, $V$ is $T$ plus Gaussian noise, clipped to $[0,1]$; $H(T\mid V)$ is zero without noise and otherwise depends on the images and the noise level, with no fixed bound like rotation's. What the rest of the corrupted image $C$ can supply is $I(T;C\mid V)\le H(T\mid V)$, so the same bounds limit what each corruption can teach from context.

\paragraph{The dilution control (Sect.~\ref{sec:setup}).} Let a batch contain images $i$ with corrupted-pixel sets $M_i$, empty for the uncorrupted images of the dilution control, and per-pixel losses $\rho_u$, so that Eq.~\ref{eq:loss} reads $\mathcal{L}=\sum_i\sum_{u\in M_i}\rho_u\big/\sum_i|M_i|$. Which images are erased, and which of their patches, does not depend on their content, and the erased images are drawn as in erase alone. Given the sets $M_i$, every term $\rho_u$ therefore has the expectation of a per-pixel erase loss, and so does $\mathcal{L}$, exactly as for erase alone; the same holds for the gradient. Only the number of terms differs: about half as many images contribute. The same argument shows that a \Mix{} weights each corruption's expected loss by its share of the corrupted pixels, which gives $L_w$ in Sect.~\ref{sec:why}.

\paragraph{Proposition~\ref{prop:select}.} Let $L_M^*=\min L_M$. For any $\theta_M\in\mathcal{S}$, optimality of $\theta_w$ gives
\[
  (1-w)\,L_M(\theta_w)+w\,L_P(\theta_w)\;\le\;(1-w)\,L_M^*+w\,L_P(\theta_M).
\]
(a) Since $L_M(\theta_w)\ge L_M^*$, this implies $L_P(\theta_w)\le L_P(\theta_M)$ for every $\theta_M\in\mathcal{S}$. (b) Rearranging gives $(1-w)\big(L_M(\theta_w)-L_M^*\big)\le w\big(L_P(\theta_M)-L_P(\theta_w)\big)$; take the minimum over $\theta_M\in\mathcal{S}$, which exists because $\mathcal{S}$ is closed and bounded. (c) By (b) and because $L_P$ is bounded below, $L_M(\theta_w)\to L_M^*$ as $w\to0$. The $\theta_w$ then lie in a bounded sublevel set of $L_M$, so limit points exist; by continuity, each limit point $\bar\theta$ satisfies $L_M(\bar\theta)=L_M^*$, so $\bar\theta\in\mathcal{S}$, and $L_P(\bar\theta)\le\min_{\mathcal{S}}L_P$ by (a). \hfill$\square$

\FloatBarrier
\section{Evidence for the formal account}
\label{app:evidence}

\paragraph{Dilution, interference and the masking loss.} Table~\ref{tab:decompall} lists, for each dataset, how much each change moved the masking loss (the erase term's training loss over the last epoch), the frozen readout and the readout after fine-tuning on 10\% of the labels or images. As in Eq.~\ref{eq:decomp}, the dilution control is compared with erase alone and each \Mix{} with the dilution control. On the long classification runs, the partners changed the masking loss by a few percent at most, while frozen accuracy fell by up to 26 points. On the shorter segmentation runs, the noise and copy partners raised it more, most on MosMedPlus, where noise nevertheless improved Dice.

\begin{table}[H]
  \centering
  \caption{Dilution and interference per dataset, with the change in the masking loss: the dilution control against erase alone and each partner's \Mix{} against the dilution control (mean $\pm$ 95\% interval). Masking loss: relative change (\%); readouts: points, frozen (as in Figure~\ref{fig:decomp}) and after fine-tuning on 10\% of the labels or images.}
  \label{tab:decompall}
  \small\setlength{\tabcolsep}{4pt}
  \begin{adjustbox}{max width=\linewidth}\begin{tabular}{llcccc}
\toprule
& & & \multicolumn{3}{c}{Partner, against the dilution control} \\
\cmidrule(lr){4-6}
Dataset & Change in & Dilution & Noise & Rotate & Copy \\
\midrule
OrganAMNIST & Masking loss (\%) & +7.3{\scriptsize\,$\pm$\,0.3} & +0.7{\scriptsize\,$\pm$\,1.5} & +1.3{\scriptsize\,$\pm$\,1.6} & +2.6{\scriptsize\,$\pm$\,1.7} \\
 & $k$-NN & \ensuremath{-}0.2{\scriptsize\,$\pm$\,0.2} & \ensuremath{-}6.1{\scriptsize\,$\pm$\,2.0} & \ensuremath{-}11.9{\scriptsize\,$\pm$\,1.5} & \ensuremath{-}26.3{\scriptsize\,$\pm$\,3.3} \\
 & FT 10\% & +0.2{\scriptsize\,$\pm$\,0.3} & +0.2{\scriptsize\,$\pm$\,0.6} & +0.1{\scriptsize\,$\pm$\,1.3} & \ensuremath{-}1.4{\scriptsize\,$\pm$\,0.8} \\
\addlinespace
Promise12 & Masking loss (\%) & +6.8{\scriptsize\,$\pm$\,12.7} & +5.9{\scriptsize\,$\pm$\,13.6} & \ensuremath{-}5.2{\scriptsize\,$\pm$\,8.1} & +7.8{\scriptsize\,$\pm$\,10.0} \\
 & Linear (Dice) & \ensuremath{-}1.8{\scriptsize\,$\pm$\,0.8} & \ensuremath{-}0.3{\scriptsize\,$\pm$\,1.9} & +0.4{\scriptsize\,$\pm$\,2.8} & \ensuremath{-}3.0{\scriptsize\,$\pm$\,2.1} \\
 & FT 10\% (Dice) & \ensuremath{-}0.6{\scriptsize\,$\pm$\,2.1} & +0.4{\scriptsize\,$\pm$\,0.6} & \ensuremath{-}0.1{\scriptsize\,$\pm$\,0.5} & \ensuremath{-}0.9{\scriptsize\,$\pm$\,2.4} \\
\addlinespace
MosMedPlus & Masking loss (\%) & +8.1{\scriptsize\,$\pm$\,3.1} & +17.0{\scriptsize\,$\pm$\,8.2} & \ensuremath{-}2.7{\scriptsize\,$\pm$\,11.4} & +16.8{\scriptsize\,$\pm$\,6.2} \\
 & Linear (Dice) & \ensuremath{-}2.0{\scriptsize\,$\pm$\,2.6} & +7.1{\scriptsize\,$\pm$\,4.1} & +1.0{\scriptsize\,$\pm$\,7.5} & +1.9{\scriptsize\,$\pm$\,6.4} \\
 & FT 10\% (Dice) & \ensuremath{-}0.1{\scriptsize\,$\pm$\,1.1} & +0.5{\scriptsize\,$\pm$\,1.7} & \ensuremath{-}0.5{\scriptsize\,$\pm$\,1.7} & +0.2{\scriptsize\,$\pm$\,1.6} \\
\addlinespace
OCTMNIST & Masking loss (\%) & +5.1{\scriptsize\,$\pm$\,0.7} & \ensuremath{-}3.5{\scriptsize\,$\pm$\,0.7} & \ensuremath{-}0.7{\scriptsize\,$\pm$\,0.6} & \ensuremath{-}0.6{\scriptsize\,$\pm$\,1.4} \\
 & $k$-NN & +2.4{\scriptsize\,$\pm$\,10.1} & \ensuremath{-}3.1{\scriptsize\,$\pm$\,5.7} & \ensuremath{-}13.7{\scriptsize\,$\pm$\,3.7} & \ensuremath{-}21.5{\scriptsize\,$\pm$\,1.9} \\
 & FT 10\% & \ensuremath{-}0.7{\scriptsize\,$\pm$\,2.3} & +1.9{\scriptsize\,$\pm$\,1.6} & \ensuremath{-}1.3{\scriptsize\,$\pm$\,4.7} & +0.4{\scriptsize\,$\pm$\,3.1} \\
\addlinespace
FHPsAOP & Masking loss (\%) & +6.2{\scriptsize\,$\pm$\,7.4} & +5.0{\scriptsize\,$\pm$\,2.4} & \ensuremath{-}1.5{\scriptsize\,$\pm$\,5.6} & +2.5{\scriptsize\,$\pm$\,5.1} \\
 & Linear (Dice) & \ensuremath{-}1.6{\scriptsize\,$\pm$\,0.9} & \ensuremath{-}1.5{\scriptsize\,$\pm$\,0.9} & +1.3{\scriptsize\,$\pm$\,0.8} & \ensuremath{-}1.5{\scriptsize\,$\pm$\,1.2} \\
 & FT 10\% (Dice) & \ensuremath{-}0.1{\scriptsize\,$\pm$\,0.3} & \ensuremath{-}0.1{\scriptsize\,$\pm$\,0.2} & \ensuremath{-}0.1{\scriptsize\,$\pm$\,0.2} & \ensuremath{-}0.1{\scriptsize\,$\pm$\,0.2} \\
\bottomrule
\end{tabular}
\end{adjustbox}
\end{table}

\paragraph{Gradients.} Every 100 steps we computed, on the same batch, the encoder gradients of the two terms of a \Mix{}'s loss, one over erase's pixels and one over the partner's, and recorded their cosine. Averaged over training after the first 10\%, the cosine ranged from \res{grad-enc-min} to \res{grad-enc-max} over datasets and partners (Table~\ref{tab:grad}); in the last 10\% of training, it lay between \res{grad-late-min} and \res{grad-late-max}.

\begin{table}[H]
  \centering
  \caption{Cosine between the encoder gradients of erase's term and the partner's term in a \Mix, averaged over training after the first 10\% (mean $\pm$ 95\% interval over seeds).}
  \label{tab:grad}
  \small
  \begin{tabular}{lccc}
\toprule
Dataset & Noise & Rotate & Copy \\
\midrule
OrganAMNIST & 0.09{\scriptsize\,$\pm$\,0.01} & 0.10{\scriptsize\,$\pm$\,0.01} & 0.05{\scriptsize\,$\pm$\,0.02} \\
Promise12 & 0.03{\scriptsize\,$\pm$\,0.03} & 0.19{\scriptsize\,$\pm$\,0.07} & 0.01{\scriptsize\,$\pm$\,0.02} \\
MosMedPlus & 0.04{\scriptsize\,$\pm$\,0.02} & 0.25{\scriptsize\,$\pm$\,0.08} & 0.04{\scriptsize\,$\pm$\,0.01} \\
OCTMNIST & 0.27{\scriptsize\,$\pm$\,0.04} & 0.24{\scriptsize\,$\pm$\,0.04} & 0.15{\scriptsize\,$\pm$\,0.01} \\
FHPsAOP & 0.03{\scriptsize\,$\pm$\,0.03} & 0.28{\scriptsize\,$\pm$\,0.07} & 0.01{\scriptsize\,$\pm$\,0.04} \\
\bottomrule
\end{tabular}

\end{table}

\paragraph{Effective rank.} Table~\ref{tab:rank} gives the effective rank of the final features on the two classification sets. Every partner lowered it towards that of a random encoder, whereas the dilution control did not. On OCT, noise lowered it about as much as rotation did, yet rotation lowered $k$-NN accuracy and noise did not: the partners changed the features whether or not that hurt the readout.

\begin{table}[H]
  \centering
  \caption{Effective rank of the final features (mean $\pm$ 95\% interval).}
  \label{tab:rank}
  \small\setlength{\tabcolsep}{4pt}
  \begin{adjustbox}{max width=\linewidth}\begin{tabular}{lcccccc}
\toprule
& & & \multicolumn{4}{c}{Erase in a 50\% Mix with} \\
\cmidrule(lr){4-7}
Dataset & Random init & Erase alone & nothing & noise & rotation & copy \\
\midrule
OrganAMNIST & 1.6{\scriptsize\,$\pm$\,0.0} & 7.6{\scriptsize\,$\pm$\,0.8} & 7.9{\scriptsize\,$\pm$\,1.7} & 3.9{\scriptsize\,$\pm$\,0.1} & 2.8{\scriptsize\,$\pm$\,0.2} & 2.2{\scriptsize\,$\pm$\,0.5} \\
OCTMNIST & 2.3{\scriptsize\,$\pm$\,0.1} & 11.6{\scriptsize\,$\pm$\,2.7} & 11.0{\scriptsize\,$\pm$\,1.8} & 6.1{\scriptsize\,$\pm$\,0.5} & 6.0{\scriptsize\,$\pm$\,0.9} & 3.0{\scriptsize\,$\pm$\,0.2} \\
\bottomrule
\end{tabular}
\end{adjustbox}
\end{table}

\FloatBarrier
\section{Replication on retinal OCT and fetal ultrasound}
\label{app:other}

We ran the same design on two more modalities. \emph{OCTMNIST} \citep{kermany2018identifying} contains 64-pixel retinal OCT scans of four classes, choroidal neovascularisation, diabetic macular oedema, drusen and normal, with 97,477 training images (103 epochs) and 1,000 test images; the test set is balanced, while the training set is dominated by normal and neovascularisation scans. \emph{FHPsAOP} is intrapartum ultrasound of the fetal head and pubic symphysis with 4,000 images \citep{bai2023fhpsaop}, taken from MedSegBench at $512\times512$ pixels; its labels are anatomical. Table~\ref{tab:other} gives the results in the format of Table~\ref{tab:main}.

The results agree with those on CT and MRI. Of the \res{oth-frozen-total} frozen comparisons, \res{oth-frozen-below} were significantly worse than erase alone and none was better. On OCT, rotation and the copy interfered with $k$-NN accuracy (\res{oct-intR-fr} and \res{oct-intC-fr} points; Table~\ref{tab:decompall}), in the same order as on CT, whereas noise did not. On fetal ultrasound, the copy's own objective lowered Dice (\res{fhp-intC-fr}), as on MRI, and so did noise's (\res{fhp-intN-fr}); rotation's did not.

\begin{table}[H]
  \centering
  \caption{OCTMNIST (accuracy, \%) and FHPsAOP (test Dice, \%), in the format of Table~\ref{tab:main} (mean $\pm$ 95\% interval over three seeds). $\uparrow$/$\downarrow$: a \Mix{} differs significantly from erase alone (paired). Bold: best pretraining per column.}
  \label{tab:other}
  \small\setlength{\tabcolsep}{3pt}
  \begin{adjustbox}{max width=\linewidth}\begin{tabular}{lcccc}
\toprule
& \multicolumn{2}{c}{OCTMNIST (retinal OCT, accuracy)} & \multicolumn{2}{c}{FHPsAOP (fetal ultrasound, Dice)} \\
\cmidrule(lr){2-3}\cmidrule(lr){4-5}
Pretraining & $k$-NN & FT 10\% & Linear & FT 10\% \\
\midrule
Random init & 38.5{\scriptsize\,$\pm$\,1.3} & 84.9{\scriptsize\,$\pm$\,2.4} & 65.5{\scriptsize\,$\pm$\,0.4} & 89.7{\scriptsize\,$\pm$\,0.1} \\
Erase (masking) & 59.6{\scriptsize\,$\pm$\,7.3} & 86.2{\scriptsize\,$\pm$\,1.9} & \textbf{78.3}{\scriptsize\,$\pm$\,1.5} & \textbf{90.5}{\scriptsize\,$\pm$\,0.4} \\
Noise & 52.1{\scriptsize\,$\pm$\,5.5} & \textbf{89.3}{\scriptsize\,$\pm$\,3.2} & 69.8{\scriptsize\,$\pm$\,1.5} & 89.6{\scriptsize\,$\pm$\,0.3} \\
Rotate & 43.2{\scriptsize\,$\pm$\,1.5} & 85.1{\scriptsize\,$\pm$\,2.4} & 75.8{\scriptsize\,$\pm$\,0.5} & 90.1{\scriptsize\,$\pm$\,0.2} \\
\midrule
Erase + noise & 58.9{\scriptsize\,$\pm$\,2.3} & 87.4{\scriptsize\,$\pm$\,0.4} & 75.1{\scriptsize\,$\pm$\,1.1}\textsuperscript{$\downarrow$} & 90.2{\scriptsize\,$\pm$\,0.1} \\
Erase + rotate & 48.3{\scriptsize\,$\pm$\,1.0}\textsuperscript{$\downarrow$} & 84.3{\scriptsize\,$\pm$\,3.1} & 77.9{\scriptsize\,$\pm$\,0.7} & 90.3{\scriptsize\,$\pm$\,0.1} \\
Erase + copy & 40.5{\scriptsize\,$\pm$\,2.6}\textsuperscript{$\downarrow$} & 86.0{\scriptsize\,$\pm$\,3.3} & 75.2{\scriptsize\,$\pm$\,1.2}\textsuperscript{$\downarrow$} & 90.3{\scriptsize\,$\pm$\,0.1} \\
Erase + nothing & \textbf{62.0}{\scriptsize\,$\pm$\,3.4} & 85.5{\scriptsize\,$\pm$\,1.6} & 76.7{\scriptsize\,$\pm$\,1.5}\textsuperscript{$\downarrow$} & 90.3{\scriptsize\,$\pm$\,0.3} \\
\bottomrule
\end{tabular}
\end{adjustbox}
\end{table}

\FloatBarrier
\section{Initial experiments}
\label{app:initial}

This study grew out of initial experiments on natural images, CIFAR-10 \citep{krizhevsky2009learning} and Tiny ImageNet \citep{le2015tiny}, and on abdominal CT (OrganAMNIST), with the encoder and restoration loss of Sect.~\ref{sec:setup} and three to five seeds per arm. It varied what the methods of Sect.~1 vary when they combine corruptions or objectives. Table~\ref{tab:initial} summarises each part; differences are paired by seed, as in the main study. No combination of two corruptions was significantly better than the better of the two alone, and no remedy brought a \Mix{} back to erase alone. The auxiliary objectives helped one readout and hurt another. The main study takes the \Mix{}, the best or joint-best scheme for pairs with erase, at the best strength of each corruption.

\begin{table}[H]
  \centering
  \caption{Initial experiments: what was varied, on which data and readout, and what we found (mean $\pm$ 95\% interval where given).}
  \label{tab:initial}
  \small
  \begin{tabular}{>{\raggedright\arraybackslash}p{0.31\linewidth}>{\raggedright\arraybackslash}p{0.17\linewidth}>{\raggedright\arraybackslash}p{0.42\linewidth}}
    \toprule
    What was varied & Data; readout & Result \\
    \midrule
    Strength of each corruption: rate, patch size, noise level & CIFAR-10, Tiny ImageNet, OrganAMNIST; \mbox{FT 10\%} & Each corruption has a best strength. Noise on CIFAR-10 rose from 61.9 (plain autoencoding) to 76.1 at $\sigma=0.05$ and fell to 66.6 at $\sigma=0.4$. \\
    \addlinespace
    How two corruptions are combined: on the same patches in series, on different patches, on different images (\Mix), in two views, or one after the other; five pairs, including pixel shuffling and intensity changes & CIFAR-10, Tiny ImageNet, OrganAMNIST; \mbox{FT 10\%} & In none of the nine pair--dataset combinations was the best scheme significantly better than the better corruption alone; four were significantly worse, by 2.7 to 8.1 points. The scheme changed accuracy by up to 3.8 points. \\
    \addlinespace
    Share of each corruption: erase on 10\% to 90\% of the images, with noise or rotation & CIFAR-10; \mbox{$k$-NN} & Every share was significantly below erase alone, by 9.9 to 21.4 points. \\
    \addlinespace
    Auxiliary objectives: heads that predict where and how patches were corrupted (here, rotated), alone and together (five seeds) & CIFAR-10, rotation; linear probes & Both heads together lowered the final-layer probe by $2.0\pm1.7$ points and raised a multi-depth probe by $1.3\pm0.8$; adding the head that predicts the rotation lowered the final-layer probe by $3.1\pm1.1$ on average. \\
    \addlinespace
    Multi-task remedies in the 50\% \Mix: re-weighting the two losses, a decoder per corruption, PCGrad \citep{yu2020gradient} between the two corruptions' loss terms, one corruption after the other & CIFAR-10; \mbox{$k$-NN} & None brought the \Mix{} back to erase alone: all stayed 11.2 to 20.5 points below it. The two gradients conflicted on only 13--16\% of steps, and PCGrad changed the \Mix{} by less than 1 point. \\
    \bottomrule
  \end{tabular}
\end{table}

\end{document}